\documentclass{amia}

\usepackage{lipsum} 
\usepackage{amsmath, amssymb}
\usepackage{booktabs}
\usepackage{siunitx}
\usepackage{ulem}
\usepackage{graphicx}
\usepackage{caption}
\usepackage{adjustbox}
\usepackage{multirow}
\usepackage{threeparttable} 
\usepackage{enumitem}

\makeatletter
\renewcommand{\@biblabel}[1]{\hfill #1.}
\makeatother

\begin{document}

\title{cNODE: A Continuous-Time Neural ODE Transformer for Early Sepsis Prediction}

\author{
Yiran Wang, M.S.$^{1}$, Jihoon Kim, Ph.D.$^{1,*}$
}

\institutes{$^{1}$Biomedical Informatics \& Data Science, Yale University, New Haven, CT, USA}

\maketitle

\begingroup
\renewcommand{\thefootnote}{\fnsymbol{footnote}}
\footnotetext[1]{Corresponding author: Jihoon Kim. Email: \url{jihoon.kim.jk2895@yale.edu}.}
\endgroup

\section*{Abstract}

\textit{Early prediction of sepsis from electronic health records is challenging because clinical time series are sparse, irregularly sampled, and heavily affected by missingness. We propose a continuous-time Transformer framework that explicitly models patient trajectories along clinical time. The model integrates missingness-aware token representations with neural ordinary differential equation (ODE)-based latent dynamics, allowing latent states to evolve continuously between observation times. This formulation enables more faithful modeling of irregular clinical events compared to conventional discrete-time architectures. We evaluate the approach on an ICU cohort in MIMIC-IV across multiple prediction horizons prior to sepsis onset. At the 24-hour prediction horizon, the model achieves a mean test AUROC of 0.753 and a mean test AUPRC of 0.782, outperforming the compared baselines. These results demonstrate that combining Transformer representations with continuous-time latent dynamics provides an effective approach to modeling irregular clinical time series and improving early sepsis risk prediction.}

\section*{1 Introduction}
Sepsis is a life-threatening organ dysfunction caused by a dysregulated host response to infection and can lead to organ failure and morbidity~\cite{huang2025mimicsepsiscuratedbenchmarkmodeling,Singer2016Sepsis3}. Prior works~\cite{Seymour2017TimeTT, la2026global, struble2025evaluating} indicate that delaying recognition of sepsis patients causes a substantial increase in adjusted mortality. Specifically, Kumar et al.~\cite{Kumar2006HypotensionSepticShock} noted an hourly mortality increase of $3.6\text{--}9.9\%$ for patients in septic shock, demonstrating that timely identification and intervention are crucial in intensive care settings~\cite{xu-staniek-2025-multimodal}. As a result, early sepsis prediction has become an important research problem in clinical machine learning.

Traditional sepsis screening scores, such as SIRS~\cite{Bone1992Sepsis1}, qSOFA, and SOFA~\cite{Singer2016Sepsis3}, remain widely used in clinical practice because of their simplicity and interpretability~\cite{mou-etal-2026-progress}. In parallel, numerous machine learning and deep learning models have been developed to leverage electronic health record data for earlier and more accurate sepsis prediction~\cite{AbuHaweeleh2025}. Nevertheless, early sepsis prediction remains difficult because ICU time-series data are inherently irregular, sparse, and incomplete~\cite{yang-etal-2025-i2former-sepsis}. Physiological variables are recorded according to clinical need rather than at fixed analytic intervals, resulting in unevenly sampled trajectories~\cite{bajpai-kaul-2025-dynedges-tgn}. To make such data usable for standard sequence models, many pipelines rely on aggregation, forward filling, or imputation. However, these preprocessing strategies are often not standardized across studies~\cite{solisgarcia-etal-2025-flexible}, and uncertainty from missing-value imputation can propagate to downstream prediction results~\cite{yin-etal-2024-sepsislab}. More importantly, such processing may obscure the true temporal evolution of patient states and weaken clinically meaningful timing information. This issue is particularly relevant for sepsis, where both short-term physiological changes and the elapsed time between observations may carry predictive value~\cite{tang-zhang-li-2024-sepsis-transformer}.

These challenges motivate models that can represent patient trajectories in continuous time while preserving irregular temporal structure. Although many existing sequence models operate on discretized time grids~\cite{tang-zhang-li-2024-sepsis-transformer,solisgarcia-etal-2025-flexible,prithula-etal-2025-ml-sepsis, zhu-etal-2025-ka-transformer-sepsis}, where they often use fixed hourly features, the exact timing between clinical observations may itself carry useful information for early sepsis prediction. Neural ODEs provide a principled framework for modeling latent state evolution in continuous time and are therefore well suited to irregularly sampled ICU time series. At the same time, Transformer-based architectures are effective at learning complex interactions among multivariate clinical variables~\cite{tang-zhang-li-2024-sepsis-transformer,zhu-etal-2025-ka-transformer-sepsis}. 

Continuous-time and time-aware Transformers have recently been applied to irregular clinical data in several ways. Time-aware models such as T-LSTM~\cite{tlstm}, GRU-D~\cite{grud}, and RAPT~\cite{rapt} incorporate elapsed time or decay terms while still operating on aggregated or fixed time steps. Other approaches combine attention with neural differential equations: ContiFormer~\cite{chen2023contiformer} makes the attention operation itself continuous, while the continuous patient-state attention model~\cite{chauhan2024continuous} applies a Neural ODE to regularize the series before attention. Continuous-depth ODE Transformers~\cite{tong2025neuralodetransformersanalyzing} instead treat the ODE time variable as network depth with time-varying weights. 

Motivated by these complementary strengths, we develop a Neural ODE-based Transformer framework for early sepsis prediction that combines missingness-aware temporal representations with continuous-time latent dynamics. The contributions of our work are:
\vspace{-0.3em}
\begin{itemize}[leftmargin=*, itemsep=0.15em, topsep=0.15em]
    \item We introduce cNODE, which combines missingness-aware tokenization with a Transformer-based ODE vector field to evolve the full latent token sequence, including a global classification token, over elapsed clinical time. The network weights remain fixed during integration, while the vector field receives physical time as an input. This formulation differs from approaches that make attention itself continuous or use ODE time to represent network depth.

    \item We provide empirical analysis of the proposed design to examine the value of continuous-time modeling and missingness-aware temporal representation for clinical time-series prediction.
\end{itemize}
\vspace{-0.6em}

\section*{2 Materials and Methods}
This section describes our proposed Continuous-time Neural ODE Transformer method in early sepsis prediction. We first detail the dataset, the problem formulation and our data representation and tokenization strategy, followed by a comprehensive description of our method.

\subsection*{2.1 Dataset and problem setup}
We extract the study cohort from MIMIC-IV~\cite{johnson2023mimic, mimic_iv_data} dataset, a publicly accessible electronic health record dataset. Eligible participants were adult patients with ICU length of stay exceeding 36 hours. For each patient, we select their first ICU stay. The study considers ten candidate dynamic clinical variables: heart rate (HR), respiratory rate (RR), oximetry saturation (SpO$_2$), mean arterial pressure (MAP), temperature, white blood cell count (WBC), creatinine, platelet count, lactate, and bilirubin. After statistical screening and missingness analysis (Section~3.1), eight are retained for modeling; lactate and bilirubin are excluded owing to weak univariate association and high missingness.

MIMIC-IV is a single-center database derived from a large tertiary academic medical
center (Beth Israel Deaconess Medical Center, Boston, MA) with a mature, fully
electronic clinical information system. ICU physiological measurements are captured
at the bedside by the clinical information system and laboratory results by the
hospital laboratory system during routine clinical care. Because measurements are
recorded according to clinical need rather than on a fixed schedule, the resulting
time series are irregularly sampled and exhibit variable missingness across
variables (Section~3.1.2). To improve the reliability of the extracted measurements,
we harmonized units and
removed physiologically implausible values using per-variable plausibility ranges
before binning and aggregation. Table~\ref{tab:table1_cohort} summarizes the baseline
characteristics of the evaluated cohort by sepsis status. Sepsis labels and onset times are derived from the Sepsis-3 cohort in \texttt{mimiciv\_derived.sepsis3} table~\cite{johnson2023mimic,johnson2018mimic} where a patient is defined as a case$(y=1)$ if it had a documented Sepsis-3 onset time $o$, and a control $(y=0)$ otherwise. We define an anchor time $\mathrm{t_{anchor}}$ for each stay to construct comparable retrospective observation windows. For cases, the anchor time was set to the sepsis onset time $\mathrm{t_{anchor}=o}$, with $\mathrm{o \in\left[t_{\mathrm{in}}, t_{\mathrm{end}}\right]}$. For controls, we match the time-in-stay distribution of cases by first computing case offsets by calculating $\mathrm{\Delta_{case}=t_{anchor, case}-t_{in}}$, then sample $\Delta$ for each control from the empirical distribution of $\mathrm{\Delta_{case}}$. The control index time is defined as $\mathrm{t_{anchor}=\min \left(t_{in}+\Delta, t_{end}\right)}$.

\begin{table}[!t]
\centering
\caption{Baseline characteristics of the study cohort}
\label{tab:table1_cohort}
\setlength{\tabcolsep}{4pt}
\renewcommand{\arraystretch}{0.95}
\small
\begin{adjustbox}{max width=\textwidth}
\begin{tabular}{lcccc}
\toprule
Characteristic & Overall (N=5073) & Control (n=2405) & Sepsis (n=2668) & $p$-value \\
\midrule
No. of ICU stays & 5073 & 2405 & 2668 &  \\
Age, years, mean $\pm$ SD & 63.0 $\pm$ 16.9 & 63.0 $\pm$ 16.9 & 63.0 $\pm$ 16.9 & 0.911 \\
Male sex, n (\%) & 2745 (54.1) & 1296 (53.9) & 1449 (54.3) & 0.785 \\
Race, n (\%) &  &  &  & $<0.001$ \\
\quad White & 3135 (61.8) & 1557 (64.7) & 1578 (59.1) &  \\
\quad Black & 474 (9.3) & 237 (9.9) & 237 (8.9) &  \\
\quad Hispanic/Latino & 202 (4.0) & 98 (4.1) & 104 (3.9) &  \\
\quad Asian & 158 (3.1) & 74 (3.1) & 84 (3.1) &  \\
\quad Other/Unknown & 1104 (21.8) & 439 (18.3) & 665 (24.9) &  \\
First ICU care unit, n (\%) &  &  &  & $<0.001$ \\
\quad MICU & 714 (14.1) & 303 (12.6) & 411 (15.4) &  \\
\quad MICU/SICU & 535 (10.5) & 239 (9.9) & 296 (11.1) &  \\
\quad SICU & 855 (16.9) & 369 (15.3) & 486 (18.2) &  \\
\quad CVICU & 658 (13.0) & 371 (15.4) & 287 (10.8) &  \\
\quad CCU & 585 (11.5) & 328 (13.6) & 257 (9.6) &  \\
\quad TSICU & 714 (14.1) & 303 (12.6) & 411 (15.4) &  \\
\quad Neuro ICU/stepdown & 969 (19.1) & 483 (20.1) & 486 (18.2) &  \\
\quad Other & 43 (0.8) & 9 (0.4) & 34 (1.3) &  \\
Admission type, n (\%) &  &  &  & $<0.001$ \\
\quad Emergency & 2692 (53.1) & 1196 (49.7) & 1496 (56.1) &  \\
\quad Urgent & 929 (18.3) & 379 (15.8) & 550 (20.6) &  \\
\quad Observation & 928 (18.3) & 516 (21.5) & 412 (15.4) &  \\
\quad Elective & 91 (1.8) & 48 (2.0) & 43 (1.6) &  \\
\quad Surgical same-day & 433 (8.5) & 266 (11.1) & 167 (6.3) &  \\
SOFA (first 24h), median [IQR] & 3.0 [1.0, 5.0] & 2.0 [1.0, 4.0] & 3.0 [2.0, 5.0] & $<0.001$ \\
Charlson comorbidity index, median [IQR] & 5.0 [3.0, 7.0] & 4.0 [2.0, 7.0] & 5.0 [3.0, 7.0] & 0.066 \\
ICU length of stay, days, median [IQR] & 4.1 [2.3, 8.9] & 2.6 [1.9, 3.9] & 7.8 [4.2, 14.0] & $<0.001$ \\
In-hospital mortality, n (\%) & 572 (11.3) & 125 (5.2) & 447 (16.8) & $<0.001$ \\
\bottomrule
\end{tabular}
\end{adjustbox}
\par\vspace{2pt}
\end{table}

The early sepsis prediction problem is defined as estimating the probability that an ICU stay will develop sepsis at a prediction time $\mathrm{t_{pred}}$, where $\mathrm{t_{pred}}$ is defined $\mathrm{h}$ hours prior to anchor time $\mathrm{t_{anchor}}$:
$$
\mathrm{t_{pred}=t_{anchor}-h}
$$

For each prediction horizon $\mathrm{h}$, the model input is a fixed context window of 24 hours $\mathrm{\left[t_{pred}-24, t_{pred}\right]}$. We exclude stays where $\mathrm{t_{anchor} \leq t_{in}}$ and where $\mathrm{t_{anchor}>t_{end}}$.

\subsection*{2.2 Data representation and tokenization}
We denote the cohort as $\mathcal{D}=\{(X_i, y_i)\}_{i=1}^N$, where $i$ indexes ICU stays, $N$ is the number of stays, $y_i\in\{0,1\}$ is the sepsis label. $F$ is the number of dynamic features used for modeling ($F=8$). For stay $i$, raw measurements are recorded at irregular times. We standardize timestamps by mapping each measurement time $t$ to a 5-minute bin, denoted by $\tilde{t}=\lfloor t \rfloor_{5\text{min}}$. If multiple measurements of the same feature fall into the same bin, we aggregate them by their mean. Importantly, we retain only bins containing at least one measurement rather than constructing a fully dense 5-minute grid, so the time interval between two consecutive bins is not always the same. We represent the binned data for each stay $i$ by a value matrix $X_i^\top=
\begin{bmatrix}
x_{i,1} & x_{i,2} & \cdots & x_{i,T_i}
\end{bmatrix}
\in\mathbb{R}^{F\times T_i}$ where $T_i$ is the number of retained time bins for stay $i$ and each column vector $x_{i, j} \in \mathbb{R}^F$ is the feature vector at the $j$th time bin. $M_i^\top=
\begin{bmatrix}
m_{i,1} & m_{i,2} & \cdots & m_{i,T_i}
\end{bmatrix}
\in\{0,1\}^{F\times T_i}
$ is the missing mask matrix generated from $X_i$,
where each column vector $m_{i,j}\in\{0,1\}^F$ indicates whether each feature is observed at the $j$th time bin. For each feature, we further define a per-feature gap vector $\Delta \tilde{t}_{i,j}\in\mathbb{R}^F$, whose entries give the elapsed time since that feature was last observed, and use the transformed gap feature $\log(1+\Delta \tilde{t}_{i,j})\in\mathbb{R}^F$ as part of the model input. For each dynamic time step $j$, we construct a token from four components: the masked observed value $X\odot M$, the observation mask $M$ to capture informative missingness, the irregular time gap feature $\log(1+\Delta \tilde{t}_{i,j})$, and forward-filled last observed value $X_{last}$. Formally, for each stay $i$ and retained time step $j$, we have:
$$
z_{i, j}^{\mathrm{raw}}=\left[x_{i, j} \odot m_{i, j},\; m_{i, j},\; \log(1+\Delta \tilde{t}_{i,j}),\; x_{i, j}^{\mathrm{last}}\right] \in \mathbb{R}^{4 F}
$$
\subsection*{2.3 Continuous-time Neural ODE Transformer}

In this study, we propose cNODE, an irregular-time Neural ODE Transformer, designed to evolve patient representations over time using clinical tokens for early sepsis prediction. Our study first projects raw dynamic token $z_{i,j}^{\mathrm{raw}}$ into a $d$-dimensional latent space 
\[
e_{i,j}^{\mathrm{dyn}}=\phi_{\mathrm{dyn}}(z_{i,j}^{\mathrm{raw}})\in\mathbb{R}^{d},
\]
where $\phi_{\mathrm{dyn}}$ denotes a learnable two-layer feed-forward projection with GELU activation. We then compute a time embedding from the corresponding timestamp $t_{i,j}$ using a sinusoidal time embedding followed by a learnable linear projection, and add it to the projected token representation:
\[
e_{i,j}^{0}=e_{i,j}^{\mathrm{dyn}}+e_{i,j}^{\mathrm{time}}.
\]
Inspired by BERT~\cite{devlin2019bertpretrainingdeepbidirectional}, we prepend a learned classification token to the temporal token sequence. The resulting input sequence is $H_i^0=\left[h_{\mathrm{cls}}, e_{i, 1}^0, e_{i, 2}^0, \ldots, e_{i, T_i}^0\right]$.

\paragraph{Pre-ODE fusion block.} 
Before continuous-time evolution, we apply a Transformer-style fusion block to the input sequence. The block consists of self-attention ($\mathrm{Attn}$) and a position-wise feed-forward network ($\mathrm{FFN}$) with residual connections and layer normalization ($\mathrm{LN}$). Formally, the fused representation is written as
\[
H_i(0)=\mathrm{FusionBlock}(H_i^{0}).
\]

\paragraph{Continuous-time token dynamics.} 
Given the initial sequence representation $H_i(0)$ for stay $i$, which contains the learned $[\mathrm{CLS}]$ token and all temporal tokens, we evolve the full latent token sequence through continuous-time dynamics. This formulation differs from continuous-depth Neural ODE Transformers such as Tong et al.~\cite{tong2025neuralodetransformersanalyzing}, in which time corresponds to continuous network depth and the Transformer weights are parameterized as time-varying functions of the layer index. In our setting, the dynamics are governed by a Transformer-style vector field $f_\theta$, and the ODE is solved independently for each patient over their clinical timestamps. Specifically, the latent dynamics are defined as:
\[
\frac{dH_i(t)}{dt}=f_{\theta}(t,H_i(t)),
\]
where the vector field $f_{\theta}$ is parameterized by layer normalization, multi-head self-attention, and a position-wise feed-forward network with learnable residual scaling parameters. For a latent sequence state $H(t) \in \mathbb{R}^{L \times d}$ containing $L=T_i+1$ tokens (the $[\mathrm{CLS}]$ token and the $T_i$ temporal tokens), the vector field is defined as:
$$
f_\theta(t, H(t))
=
\lambda_a \,\mathrm{Attn}_\theta\!\left(\mathrm{LN}\!\left(H_\psi(t)\right)\right)
+
\lambda_b \,\mathrm{FFN}_\theta\!\left(\mathrm{LN}\!\left(H_\psi(t)\right)\right),
$$
where $\lambda_a$ and $\lambda_b$ are learnable scaling parameters. Time conditioning is achieved by mapping the scalar ODE time $t$ into a sinusoidal embedding, denoted as $\psi(t) \in \mathbb{R}^d$. Prior to the attention and feed-forward operations, this time embedding is broadcast across all $L$ tokens to yield the time-conditioned state $H_\psi(t)$, defined as:
$$
H_\psi(t)=H(t)+\mathbf{1}_L \psi(t)^{\top},
$$
where $\mathbf{1}_L \in \mathbb{R}^{L \times 1}$ is a column vector of ones. In this way, the ODE derivative is governed by a continuous-time Transformer operator, so that $f_\theta$ depends on both the instantaneous hidden state $H(t)$ and the actual physical time $t$ elapsed since the beginning of the observation window. 
This mechanism differs from that of Tong et al.~\cite{tong2025neuralodetransformersanalyzing}, who treat time as continuous network depth and define the vector field as $\frac{dH(t)}{dt}=\operatorname{Attn}_{W(t)}(H(t))+\operatorname{FFN}_{W(t)}(H(t))$, where $W(t)$ denotes time-varying weight matrices. In contrast, our formulation keeps the model weights $\theta$ fixed and injects physical time directly into the evolving latent state through the additive embedding $H_{\psi}(t)$. This design allows the model to follow true irregular clinical time intervals and better align risk prediction with the actual prediction time. Formally, for stay $i$, the hidden state at time $t_k$ is computed by integrating from the preceding valid observation time $t_{k-1}$:
\[
H_i\left(t_k\right)=H_i\left(t_{k-1}\right)+\int_{t_{k-1}}^{t_k} f_\theta\left(\tau, H_i(\tau)\right)\, d\tau.
\]

\subsection*{2.4 Prediction head and optimization}
After continuous-time evolution, we obtain a final latent sequence $H_i^{\mathrm{final}}=\left[x_i^{\mathrm{cls}}, X_i^{\mathrm{time}}\right]$ for stay $i$. Here $x_i^{\mathrm{cls}}\in\mathbb{R}^d$ is the evolved $[\mathrm{CLS}]$ token to capture global trajectory information and $X_i^{\mathrm{time}}\in\mathbb{R}^{T_i\times d}$ contains the evolved representations for each individual time point.

\paragraph{Temporal pooling and risk prediction.}
Rather than simply averaging over time, we let the model learn which time points matter most for predicting sepsis. Following the attention-pooling approach ~\cite{Er2016AttentionPC}, we compute a scalar importance score for each temporal token:
\[
u_{i,j}=a_{\phi}\!\left(x_{i,j}^{\mathrm{time}}\right), \qquad
\alpha_{i,j}=\frac{\exp(u_{i,j})}{\sum_{k=1}^{T_i}\exp(u_{i,k})},
\]
and obtain a weighted sum $h_i^{\mathrm{pool}}=\sum_{j=1}^{T_i}\alpha_{i,j}\,x_{i,j}^{\mathrm{time}}$ which helps the model focus on sudden deterioration.
The pooled temporal representation is then combined with the evolved $[\mathrm{CLS}]$ token by
\[
h_i=\frac{1}{2}\left(x_i^{\mathrm{cls}}+h_i^{\mathrm{pool}}\right).
\]
Finally, a linear layer maps $h_i$ to a sepsis risk score:
\[
\hat{r}_i=W_{\mathrm{out}}h_i+b_{\mathrm{out}},
\qquad
\hat{y}_i=\sigma(\hat{r}_i).
\]

\paragraph{Loss and optimization.}
 The model is trained with binary cross-entropy loss. All parameters are optimized using AdamW, with gradient clipping for training stability and validation AUROC for model selection.

\section*{3 Experiments and results}
In this section, we first present a feature-level analysis, including statistical feature screening and missingness assessment. We then describe the experimental setup and compare the proposed method with baseline models to evaluate its effectiveness. Finally, we conduct ablation studies to further examine the contributions of individual components of the proposed framework.

\subsection*{3.1 Feature Analysis}
\subsubsection*{3.1.1 Statistical Feature Screening and Selection}

We screened all ten candidate variables, and the results are summarized in Table~\ref{tab:feature_selection_all_horizons}. Each candidate was first assessed individually using the Mann--Whitney U test (MW) and univariate logistic regression, from which we report coefficient $p$-values, AUROC, and AUPRC. We then fitted a multivariable logistic regression (MLR) model including all candidate features to evaluate their adjusted associations with sepsis and report the corresponding coefficient $p$-values. Finally, L1-regularized logistic regression was applied as an embedded feature-selection method to identify a sparse subset of informative predictors across prediction horizons. Temperature and respiratory rate showed the strongest and most consistent univariate associations with sepsis across all prediction horizons. White blood cell count and platelet count also demonstrated stable associations, particularly at shorter horizons, while MAP and HR provided consistently available and clinically relevant vital-sign information. Creatinine and SpO$_2$ were retained as complementary predictors because they remained clinically meaningful and contributed additional information in multivariable analysis. In contrast, bilirubin and lactate were not prioritized as core predictors because of their weaker overall performance and substantially higher missingness.

\begin{table}[!h]
\centering
\caption{Feature Screening Results}
\label{tab:feature_selection_all_horizons}
\setlength{\tabcolsep}{3pt}
\renewcommand{\arraystretch}{1.05}
\begin{adjustbox}{max width=\textwidth}
\begin{tabular}{lccccc|ccccc|ccccc}
\toprule
& \multicolumn{5}{c|}{24h horizon} & \multicolumn{5}{c|}{18h horizon} & \multicolumn{5}{c}{12h horizon} \\
\cmidrule(lr){2-6} \cmidrule(lr){7-11} \cmidrule(lr){12-16}
Feature 
& AUROC & AUPRC & Univ. $p$ & MW $p$ & MLR $p$
& AUROC & AUPRC & Univ. $p$ & MW $p$ & MLR $p$
& AUROC & AUPRC & Univ. $p$ & MW $p$ & MLR $p$ \\
\midrule
Temperature 
& 0.61 & 0.66 & 4.93E-15 & 8.74E-17 & 9.09E-12
& 0.60 & 0.65 & 3.26E-18 & 6.26E-20 & 1.59E-14
& 0.59 & 0.63 & 2.05E-18 & 8.12E-21 & 1.15E-11 \\
RR
& 0.59 & 0.63 & 4.39E-14 & 8.16E-14 & 2.18E-10
& 0.60 & 0.64 & 4.18E-19 & 6.64E-19 & 2.31E-15
& 0.59 & 0.64 & 2.76E-24 & 4.62E-22 & 6.47E-16 \\
WBC
& 0.55 & 0.59 & 6.06E-06 & 1.17E-05 & 1.80E-03
& 0.55 & 0.58 & 4.87E-06 & 6.50E-07 & 1.02E-02
& 0.56 & 0.58 & 1.74E-08 & 4.32E-12 & 3.29E-03 \\
MAP
& 0.54 & 0.57 & 1.93E-03 & 1.51E-03 & 5.67E-03
& 0.55 & 0.58 & 1.83E-05 & 5.15E-05 & 1.88E-04
& 0.53 & 0.55 & 2.31E-04 & 7.13E-05 & 1.69E-02 \\
Platelet
& 0.54 & 0.58 & 1.09E-03 & 3.47E-03 & 8.78E-02
& 0.55 & 0.59 & 1.80E-05 & 4.93E-05 & 9.30E-03
& 0.56 & 0.60 & 3.43E-11 & 3.66E-11 & 1.49E-05 \\
HR
& 0.54 & 0.58 & 3.19E-03 & 5.19E-03 & 5.42E-02
& 0.54 & 0.57 & 3.02E-04 & 6.05E-04 & 6.29E-02
& 0.55 & 0.59 & 9.17E-09 & 1.93E-07 & 9.82E-01 \\
SpO$_2$
& 0.51 & 0.55 & 7.28E-01 & 4.51E-01 & 5.92E-02
& 0.48 & 0.53 & 8.82E-01 & 6.00E-01 & 2.98E-02
& 0.51 & 0.55 & 7.56E-01 & 2.88E-01 & 3.60E-03 \\
Creatinine
& 0.51 & 0.55 & 1.34E-01 & 8.28E-02 & 6.35E-01
& 0.52 & 0.56 & 6.22E-02 & 4.16E-02 & 3.17E-01
& 0.52 & 0.55 & 5.80E-03 & 1.65E-02 & 8.54E-02 \\
Bilirubin
& 0.49 & 0.55 & 5.46E-02 & 9.39E-01 & 1.36E-02
& 0.50 & 0.55 & 1.86E-02 & 8.80E-01 & 1.73E-03
& 0.49 & 0.54 & 1.91E-01 & 1.89E-01 & 2.81E-02 \\
Lactate
& 0.49 & 0.55 & 7.13E-02 & 7.61E-01 & 2.57E-01
& 0.48 & 0.53 & 1.84E-01 & 5.24E-01 & 3.47E-01
& 0.48 & 0.52 & 7.22E-01 & 4.49E-02 & 7.02E-01 \\
\bottomrule
\end{tabular}
\end{adjustbox}
\end{table}

\subsubsection*{3.1.2 Feature Missingness}

We assessed stay-level missingness in the ten-variable screening data for Table~\ref{tab:feature_selection_all_horizons}, using training splits of 1,972, 2,597, and 3,582 ICU stays at 24, 18, and 12 hours, respectively. For each variable, we divided the number of stays with no observed value in the 24-hour input window by all stays in that split; padding was excluded. Across ten variables, median missingness was 8.2\%, 10.2\%, and 11.9\% at 24, 18, and 12 hours, respectively. Bilirubin and lactate had the highest missingness at all three horizons; at 24 hours, their rates were 69.9\% (1,379/1,972) and 65.2\% (1,286/1,972), respectively. These screening splits differ from the final modeling splits (Section~3.2), and this stay-level statistic differs from Table~\ref{tab:table3_selected_features_train_test}'s mean within-stay token missingness. Combining statistical screening and missingness analysis, eight variables were retained, excluding bilirubin and lactate.

\subsection*{3.2 Experiment Setup}
We conduct experiments on the MIMIC-IV ICU dataset~\cite{johnson2023mimic, mimic_iv_data}. Patients were assigned to training (72\%), validation (8\%), and test (20\%) sets before horizon-specific filtering. Hyperparameters were selected on the validation set, and final performance was evaluated on the held-out test set. Each 24-hour observation window was required to contain at least eight observed feature values. Table~\ref{tab:table3_selected_features_train_test} uses the same eight-feature inputs and splits as Table~\ref{tab:val_test_one_table_my_last}; its Train columns combine training and validation. We computed each stay's observed feature means, excluding imputed values and padding. Values were mapped back to clinical units, retaining preprocessing clipping to the training-set mean $\pm 5$ SDs. Group summaries report the mean and sample SD of these per-stay averages; stays without observations of a feature are excluded from its summary and unadjusted two-sided Welch $t$-test. Missingness is the mean across stays of the percentage of retained time tokens lacking each feature, including stays with that feature entirely missing. Temperature and respiratory rate differed between sepsis groups in all horizons and splits. Missingness was 18.2\%--24.2\% for HR, RR, SpO$_2$, and MAP, 76.4\%--77.2\% for temperature, and 93.4\%--94.1\% for laboratory features.

\begin{table}[!h]
\centering
\caption{Summary statistics for the eight-feature cohorts used in Table~\ref{tab:val_test_one_table_my_last}. Values are mean $\pm$ sample standard deviation (SD) of per-stay observed means. Train includes validation; statistical definitions are given in Section~3.2.}
\label{tab:table3_selected_features_train_test}
\setlength{\tabcolsep}{4pt}
\renewcommand{\arraystretch}{1.08}
\begin{adjustbox}{max width=\textwidth}
\begin{tabular}{lcccccccc}
\toprule
& \multicolumn{2}{c}{Sepsis Negative} & \multicolumn{2}{c}{Sepsis Positive} & \multicolumn{2}{c}{p-value} & \multicolumn{2}{c}{Missingness (\%)} \\
\cmidrule(lr){2-3} \cmidrule(lr){4-5} \cmidrule(lr){6-7} \cmidrule(lr){8-9}
Baseline characteristic & Train & Test & Train & Test & Train & Test & Train & Test \\
\midrule

\multicolumn{9}{l}{\textbf{24h prediction horizon}} \\
Number of ICU stays, $n$ & 1,054 & 244 & 1,192 & 274 & -- & -- & -- & -- \\
White blood cell count ($10^{3}/\mu$L) & 11.1 $\pm$ 5.2 & 11.3 $\pm$ 5.6 & 12.0 $\pm$ 5.6 & 11.9 $\pm$ 5.3 & $<0.001$ & 0.283 & 94.1 & 94.1 \\
Temperature ($^{\circ}$C) & 36.8 $\pm$ 0.4 & 36.9 $\pm$ 0.4 & 37.0 $\pm$ 0.5 & 37.0 $\pm$ 0.5 & $<0.001$ & 0.001 & 76.4 & 76.8 \\
Creatinine (mg/dL) & 1.2 $\pm$ 1.2 & 1.1 $\pm$ 1.1 & 1.2 $\pm$ 1.1 & 1.2 $\pm$ 1.1 & 0.706 & 0.516 & 93.7 & 93.7 \\
Platelet count ($10^{3}/\mu$L) & 207.9 $\pm$ 92.1 & 214.1 $\pm$ 101.3 & 219.8 $\pm$ 110.2 & 221.9 $\pm$ 97.3 & 0.009 & 0.414 & 94.0 & 94.0 \\
Heart rate (beats/min) & 82.5 $\pm$ 16.5 & 82.5 $\pm$ 15.9 & 85.6 $\pm$ 16.9 & 83.7 $\pm$ 18.1 & $<0.001$ & 0.410 & 18.2 & 18.3 \\
Respiratory rate (breaths/min) & 18.5 $\pm$ 3.6 & 18.6 $\pm$ 3.5 & 20.0 $\pm$ 4.2 & 20.1 $\pm$ 4.5 & $<0.001$ & $<0.001$ & 19.7 & 20.5 \\
SpO$_2$ (\%) & 96.9 $\pm$ 2.0 & 96.8 $\pm$ 1.8 & 96.9 $\pm$ 2.2 & 97.0 $\pm$ 2.2 & 0.996 & 0.449 & 19.6 & 19.4 \\
Mean arterial pressure (mmHg) & 82.7 $\pm$ 12.8 & 83.1 $\pm$ 13.1 & 83.6 $\pm$ 12.6 & 84.3 $\pm$ 13.0 & 0.070 & 0.300 & 21.3 & 21.1 \\

\addlinespace[4pt]
\multicolumn{9}{l}{\textbf{18h prediction horizon}} \\
Number of ICU stays, $n$ & 1,398 & 346 & 1,549 & 375 & -- & -- & -- & -- \\
White blood cell count ($10^{3}/\mu$L) & 11.2 $\pm$ 5.5 & 11.4 $\pm$ 5.8 & 12.1 $\pm$ 5.5 & 12.5 $\pm$ 5.5 & $<0.001$ & 0.024 & 94.0 & 93.7 \\
Temperature ($^{\circ}$C) & 36.8 $\pm$ 0.4 & 36.8 $\pm$ 0.5 & 37.0 $\pm$ 0.5 & 37.0 $\pm$ 0.6 & $<0.001$ & $<0.001$ & 76.6 & 77.2 \\
Creatinine (mg/dL) & 1.2 $\pm$ 1.2 & 1.1 $\pm$ 1.1 & 1.1 $\pm$ 1.0 & 1.1 $\pm$ 1.0 & 0.091 & 0.895 & 93.8 & 93.4 \\
Platelet count ($10^{3}/\mu$L) & 207.5 $\pm$ 93.8 & 210.0 $\pm$ 98.9 & 224.2 $\pm$ 109.1 & 236.5 $\pm$ 114.1 & $<0.001$ & 0.003 & 94.0 & 93.6 \\
Heart rate (beats/min) & 82.9 $\pm$ 17.0 & 82.5 $\pm$ 16.4 & 85.3 $\pm$ 17.1 & 84.3 $\pm$ 18.0 & $<0.001$ & 0.151 & 18.4 & 18.8 \\
Respiratory rate (breaths/min) & 18.6 $\pm$ 3.7 & 18.6 $\pm$ 3.7 & 19.9 $\pm$ 4.3 & 20.0 $\pm$ 4.4 & $<0.001$ & $<0.001$ & 20.0 & 21.1 \\
SpO$_2$ (\%) & 96.9 $\pm$ 2.0 & 96.9 $\pm$ 1.9 & 96.8 $\pm$ 2.2 & 96.8 $\pm$ 2.3 & 0.676 & 0.545 & 19.8 & 20.2 \\
Mean arterial pressure (mmHg) & 82.7 $\pm$ 12.6 & 83.1 $\pm$ 12.6 & 83.8 $\pm$ 12.5 & 85.2 $\pm$ 13.1 & 0.013 & 0.031 & 22.0 & 23.0 \\

\addlinespace[4pt]
\multicolumn{9}{l}{\textbf{12h prediction horizon}} \\
Number of ICU stays, $n$ & 1,909 & 496 & 2,150 & 517 & -- & -- & -- & -- \\
White blood cell count ($10^{3}/\mu$L) & 11.1 $\pm$ 5.5 & 11.4 $\pm$ 5.7 & 12.1 $\pm$ 5.7 & 12.7 $\pm$ 5.9 & $<0.001$ & 0.001 & 94.0 & 93.8 \\
Temperature ($^{\circ}$C) & 36.8 $\pm$ 0.5 & 36.8 $\pm$ 0.5 & 36.9 $\pm$ 0.5 & 36.9 $\pm$ 0.5 & $<0.001$ & $<0.001$ & 76.7 & 77.2 \\
Creatinine (mg/dL) & 1.2 $\pm$ 1.1 & 1.1 $\pm$ 1.0 & 1.1 $\pm$ 0.9 & 1.1 $\pm$ 0.9 & 0.002 & 0.557 & 93.7 & 93.5 \\
Platelet count ($10^{3}/\mu$L) & 207.9 $\pm$ 93.8 & 209.6 $\pm$ 91.3 & 228.7 $\pm$ 109.2 & 241.4 $\pm$ 123.7 & $<0.001$ & $<0.001$ & 94.0 & 93.7 \\
Heart rate (beats/min) & 83.3 $\pm$ 17.3 & 81.9 $\pm$ 16.4 & 85.7 $\pm$ 17.7 & 85.0 $\pm$ 18.1 & $<0.001$ & 0.004 & 19.1 & 19.9 \\
Respiratory rate (breaths/min) & 18.7 $\pm$ 3.9 & 18.6 $\pm$ 3.9 & 19.9 $\pm$ 4.5 & 20.1 $\pm$ 4.7 & $<0.001$ & $<0.001$ & 20.4 & 21.9 \\
SpO$_2$ (\%) & 96.9 $\pm$ 2.0 & 96.9 $\pm$ 2.0 & 96.9 $\pm$ 2.3 & 96.8 $\pm$ 2.3 & 0.531 & 0.426 & 20.4 & 21.4 \\
Mean arterial pressure (mmHg) & 83.0 $\pm$ 12.7 & 83.4 $\pm$ 12.3 & 83.8 $\pm$ 12.6 & 84.1 $\pm$ 12.5 & 0.051 & 0.346 & 23.1 & 24.2 \\

\bottomrule
\end{tabular}
\end{adjustbox}
\end{table}

\paragraph{Baseline methods.}
Our study compares the proposed model with the following baseline methods:
\vspace{-0.3em}
\begin{itemize}[leftmargin=*, itemsep=0.15em, topsep=0.15em]
  \item T-LSTM~\cite{tlstm} : An LSTM model for irregular time intervals that uses time gaps to decay memory.
  \item GRU-D~\cite{grud} : A GRU model that learns decay rates and imputes missing values during training.
  \item RAPT~\cite{rapt} : A Transformer model that uses time-gap-aware attention for irregular timestamps.
\end{itemize}
\vspace{-0.6em}

\paragraph{Evaluation metrics.}
We compare the model performance using the Area Under the Receiver Operating Characteristic curve (AUROC) and the Area Under the Precision-Recall Curve (AUPRC). Furthermore, we report Sensitivity (Sen) and Specificity (Spe) to explicitly quantify the model's ability to correctly identify true positive and true negative cases, respectively.

\paragraph{Implementation details.}

We trained the cNODE model on the Yale Bouchet cluster with 32GB memory and an NVIDIA RTX 5000 Ada GPU. The architecture was configured with a latent dimension of $d=64$, 4 attention heads, and a hidden feed-forward dimension of 128. We compute continuous-time dynamics using the \texttt{dopri5} solver, setting relative and absolute tolerances to $10^{-3}$ and $10^{-4}$, respectively. Models were trained using AdamW (batch size 64, learning rate 4e-4, weight decay 1e-4) for a maximum of 40 epochs. The learning rate was decayed by a factor of 0.5 upon validation plateau (patience 3, minimum LR 1e-6). Training terminates via early stopping if the validation AUROC does not improve by at least 1e-4 for 10 consecutive epochs. Training was repeated with random seeds 0, 1, and 2 on fixed data splits.

\subsection*{3.3 Experiment results and analysis}
Table~\ref{tab:val_test_one_table_my_last} compares cNODE with the baselines across three prediction horizons ($h=12, 18, 24$). Among the 24 metric comparisons (three horizons $\times$ two splits $\times$ four metrics), cNODE ranks first outright in 17 and ties for first in one at the displayed precision (24-hour validation sensitivity: 0.657 for both cNODE and RAPT). Its mean AUROC and AUPRC are highest in both the validation and test sets at all three horizons, indicating consistently stronger discrimination than the baselines.

\begin{table*}[!t]
\centering
\caption{Validation and test performance at different prediction horizons. Values are mean $\pm$ sample standard deviation over three training runs (seeds 0, 1, and 2). Bold/underline indicates the best/second.}
\label{tab:val_test_one_table_my_last}
\renewcommand{\arraystretch}{1.15}
\setlength{\tabcolsep}{4pt}
\begin{threeparttable}
\small
\begin{adjustbox}{max width=\textwidth}
\begin{tabular}{llcccccccc}
\toprule
\multirow{2}{*}{Horizon} & \multirow{2}{*}{Model}
& \multicolumn{4}{c}{Val} & \multicolumn{4}{c}{Test} \\
\cmidrule(lr){3-6}\cmidrule(lr){7-10}
& & AUROC & AUPRC & Sen & Spe & AUROC & AUPRC & Sen & Spe \\
\midrule
\multirow{4}{*}{$h=24$}
& RAPT   & \uline{0.768 $\pm$ 0.016} & \uline{0.841 $\pm$ 0.011} & \textbf{0.657 $\pm$ 0.060} & 0.704 $\pm$ 0.069
         & \uline{0.732 $\pm$ 0.012} & \uline{0.752 $\pm$ 0.013} & \textbf{0.680 $\pm$ 0.062} & 0.627 $\pm$ 0.091 \\
& T-LSTM & 0.688 $\pm$ 0.006 & 0.791 $\pm$ 0.008 & 0.582 $\pm$ 0.030 & \uline{0.742 $\pm$ 0.026}
         & 0.673 $\pm$ 0.013 & 0.694 $\pm$ 0.014 & 0.568 $\pm$ 0.055 & \uline{0.660 $\pm$ 0.047} \\
& GRU-D  & 0.658 $\pm$ 0.006 & 0.755 $\pm$ 0.013 & \uline{0.606 $\pm$ 0.044} & 0.638 $\pm$ 0.033
         & 0.653 $\pm$ 0.034 & 0.653 $\pm$ 0.038 & 0.616 $\pm$ 0.063 & 0.628 $\pm$ 0.043 \\
& cNODE  & \textbf{0.807 $\pm$ 0.005} & \textbf{0.875 $\pm$ 0.002} & \textbf{0.657 $\pm$ 0.077} & \textbf{0.763 $\pm$ 0.066}
         & \textbf{0.753 $\pm$ 0.004} & \textbf{0.782 $\pm$ 0.007} & \uline{0.641 $\pm$ 0.094} & \textbf{0.712 $\pm$ 0.103} \\
\midrule
\multirow{4}{*}{$h=18$}
& RAPT   & \uline{0.756 $\pm$ 0.006} & \uline{0.827 $\pm$ 0.005} & 0.600 $\pm$ 0.095 & \textbf{0.754 $\pm$ 0.085}
         & \uline{0.739 $\pm$ 0.005} & \uline{0.753 $\pm$ 0.004} & 0.636 $\pm$ 0.096 & \uline{0.690 $\pm$ 0.077} \\
& T-LSTM & 0.659 $\pm$ 0.008 & 0.752 $\pm$ 0.007 & \uline{0.661 $\pm$ 0.025} & 0.611 $\pm$ 0.014
         & 0.687 $\pm$ 0.006 & 0.680 $\pm$ 0.010 & \uline{0.669 $\pm$ 0.008} & 0.611 $\pm$ 0.013 \\
& GRU-D  & 0.681 $\pm$ 0.022 & 0.766 $\pm$ 0.014 & \textbf{0.663 $\pm$ 0.043} & 0.601 $\pm$ 0.024
         & 0.676 $\pm$ 0.009 & 0.656 $\pm$ 0.005 & \textbf{0.671 $\pm$ 0.043} & 0.599 $\pm$ 0.012 \\
& cNODE  & \textbf{0.784 $\pm$ 0.012} & \textbf{0.853 $\pm$ 0.003} & 0.655 $\pm$ 0.065 & \uline{0.751 $\pm$ 0.053}
         & \textbf{0.747 $\pm$ 0.007} & \textbf{0.763 $\pm$ 0.010} & 0.654 $\pm$ 0.066 & \textbf{0.695 $\pm$ 0.084} \\
\midrule
\multirow{4}{*}{$h=12$}
& RAPT   & \uline{0.735 $\pm$ 0.007} & \uline{0.792 $\pm$ 0.008} & 0.653 $\pm$ 0.011 & \uline{0.669 $\pm$ 0.033}
         & \uline{0.715 $\pm$ 0.006} & \uline{0.723 $\pm$ 0.004} & 0.668 $\pm$ 0.043 & \uline{0.632 $\pm$ 0.060} \\
& T-LSTM & 0.648 $\pm$ 0.016 & 0.721 $\pm$ 0.015 & \uline{0.671 $\pm$ 0.041} & 0.550 $\pm$ 0.050
         & 0.686 $\pm$ 0.001 & 0.687 $\pm$ 0.002 & 0.678 $\pm$ 0.046 & 0.595 $\pm$ 0.030 \\
& GRU-D  & 0.652 $\pm$ 0.007 & 0.714 $\pm$ 0.001 & \textbf{0.679 $\pm$ 0.010} & 0.523 $\pm$ 0.019
         & 0.701 $\pm$ 0.007 & 0.692 $\pm$ 0.005 & \textbf{0.707 $\pm$ 0.004} & 0.585 $\pm$ 0.020 \\
& cNODE  & \textbf{0.753 $\pm$ 0.007} & \textbf{0.817 $\pm$ 0.003} & 0.645 $\pm$ 0.163 & \textbf{0.683 $\pm$ 0.141}
         & \textbf{0.752 $\pm$ 0.007} & \textbf{0.757 $\pm$ 0.004} & \uline{0.689 $\pm$ 0.164} & \textbf{0.648 $\pm$ 0.168} \\
\bottomrule
\end{tabular}
\end{adjustbox}
\end{threeparttable}
\end{table*}

The superior performance of cNODE is consistent with its model design. Specifically, the model evolves the latent token sequence continuously over each patient’s real ICU timestamps rather than over a fixed regular grid, allowing it to better capture irregular temporal dynamics in the clinical trajectory. In addition, the Transformer-style ODE vector field further enhances representation learning by modeling interactions among temporal tokens and the global $[\mathrm{CLS}]$ token, providing a richer sequence representation than the RNN-based baselines.

We further observe that performance differences across horizons are moderate rather than dramatic. This is expected because the three horizon-specific tasks are derived from the same set of patient stays, with the main difference being the location of the prediction time before sepsis onset. For positive samples, the prediction time is defined as $t_{\mathrm{pred}} = t_{\mathrm{onset}} - h$, and each sample is represented by a backward-looking clinical context window ending at $t_{\mathrm{pred}}$. As a result, adjacent horizons yield highly related input distributions, leading to only moderate variation in predictive performance.

\subsection*{3.4 Ablation study}

We perform ablation studies to examine the contribution of each component of cNODE using the following variants:
\vspace{-0.3em}
\begin{itemize}[leftmargin=*, itemsep=0.1em, topsep=0.1em, parsep=0pt, partopsep=0pt]
  \item cNODE w/o ODE block: removes the continuous-time ODE module.
  \item cNODE w/o ODE-time input: removes $\psi(t)^\top$ from the ODE vector field while preserving the ODE block.
  \item cNODE w/o missingness mask: removes the observation mask $M$ from the input.
  \item cNODE w/o time-gap: removes the irregular time gap feature $\log(1+\Delta \tilde{t}_{i,j})$.
  \item cNODE with mean pooling: replaces the final aggregation step with mean pooling.
  \item cNODE with RK4 solver: uses a fourth-order Runge--Kutta (RK4) solver to integrate the ODE.
\end{itemize}
\vspace{-0.6em}

The ablation results in Table~\ref{tab:ablation} show that removing the ODE block reduces both AUROC and AUPRC, indicating that the continuous-time latent evolution contributes to the overall discriminative performance of cNODE. In contrast, removing the ODE-time input leads to a slight decrease in AUPRC and a marginal change in AUROC. These results suggest that the ODE-time input has a relatively limited effect on ranking performance, but influences the operating characteristics of the model, particularly the balance between sensitivity and specificity.

\begin{table}[ht]
\centering
\caption{Ablation study at the 24-hour prediction horizon. Values are mean $\pm$ sample standard deviation over three training runs (seeds 0, 1, and 2). Bold/underline indicates the best/second.}
\begin{tabular}{lcccc}
\hline
Variant & Val AUROC & Val AUPRC & Test AUROC & Test AUPRC \\
\hline
Full model & $\mathbf{0.807 \pm 0.005}$ & $\uline{0.875 \pm 0.002}$ & $\uline{0.753 \pm 0.004}$ & $\mathbf{0.782 \pm 0.007}$ \\
w/o ODE block & $0.778 \pm 0.009$ & $0.853 \pm 0.004$ & $0.729 \pm 0.019$ & $0.757 \pm 0.015$ \\
w/o ODE-time & $0.791 \pm 0.015$ & $0.864 \pm 0.009$ & $0.737 \pm 0.006$ & $0.767 \pm 0.005$ \\
w/o missingness mask & $0.804 \pm 0.003$ & $\uline{0.875 \pm 0.006}$ & $0.751 \pm 0.006$ & $0.776 \pm 0.005$ \\
w/o time-gap & $0.796 \pm 0.020$ & $0.870 \pm 0.013$ & $0.748 \pm 0.005$ & $0.775 \pm 0.004$ \\
with mean pooling & $\uline{0.806 \pm 0.004}$ & $0.874 \pm 0.001$ & $0.749 \pm 0.004$ & $0.779 \pm 0.003$ \\
with RK4 solver & $\uline{0.806 \pm 0.006}$ & $\mathbf{0.876 \pm 0.002}$ & $\mathbf{0.754 \pm 0.003}$ & $\uline{0.781 \pm 0.009}$ \\
\hline
\end{tabular}
\label{tab:ablation}
\end{table}

\section*{4 Discussion}

In this study, we proposed cNODE, a continuous-time Neural ODE Transformer for early sepsis prediction from sparse and irregular clinical time series. Across multiple prediction horizons, cNODE achieved consistently strong performance and outperformed the baseline models on the primary discrimination metrics, AUROC and AUPRC. These findings suggest that explicitly modeling patient trajectories in continuous time is beneficial for early sepsis prediction, particularly in ICU settings where measurements are asynchronous, sparse, and frequently missing.

The experimental results indicate that an important advantage of cNODE comes from its continuous-time latent evolution. The model evolves the latent token sequence across clinical timestamps, which may better preserve the temporal structure of deterioration patterns preceding sepsis onset. In addition, the Transformer-based vector field enables interactions among temporal tokens and the global classification token during continuous-time evolution, supporting richer representation learning from multivariate clinical trajectories.

The ablation study further supports the importance of the ODE component. Removing the ODE block reduced both AUROC and AUPRC, indicating that continuous-time latent dynamics contribute to the overall discriminative performance of the model. Removing the ODE-time input reduced mean test AUROC from 0.753 to 0.737 and mean test AUPRC from 0.782 to 0.767. At a classification threshold of 0.5, mean test sensitivity decreased from 0.641 to 0.555, while specificity increased from 0.712 to 0.766. These results suggest that ODE-time conditioning affects both discrimination and the sensitivity--specificity trade-off at this threshold.

This study has several limitations. First, static covariates and treatment-related information were not included, so the model only captures part of the clinical context available in ICU care. Second, the study was evaluated on a single MIMIC-IV-derived cohort, and external validation is needed to assess generalizability. Future work will extend the framework to multimodal clinical inputs, incorporate static and intervention-related variables, and evaluate performance on external cohorts. Third, the cohort originates from a single, well-resourced academic medical center with a mature clinical information system, so measurement completeness and case mix may differ in community or lower-resource ICUs; in addition, sepsis labels are derived algorithmically from the Sepsis-3 criteria rather than by manual chart adjudication.

\section*{Acknowledgements}
This study was supported by the NIH R01LM014163.

\makeatletter
\renewcommand{\@biblabel}[1]{\hfill #1.}
\makeatother

\renewcommand{\refname}{\centering References}
\bibliography{amia}  

\end{document}